# Physics-guided neural network for infrared temperature calibration in machine tool feed systems

Yicong Hui [a, b], Shaoke Wan [a, b, c], Gaoqing Zhao [a, b], Xiaohu Li [a, b, *]

[a] *Key Laboratory of Education Ministry for Modern Design & Rotor-Bearing System, Xi’an Jiaotong University, Xi’an 710049, China*

[b] *School of Mechanical Engineering, Xi’an Jiaotong University, Xi’an 710049, China*

[c] *Zhejiang Advanced CNC Machine Tool Technology Innovation Center Co., Ltd., Taizhou 317503, China*

## Abstract

Accurate temperature monitoring is essential for characterizing thermal behavior and predicting thermal errors in machine tool feed systems. Infrared thermography enables non-contact, spatially resolved measurements, but component-dependent emissivity, inter-region reflected radiation, and viewing angle variations on curved surfaces degrade measurement accuracy. To address these issues, this study proposes a physics-guided U-Net (PG-UNet) for infrared temperature calibration. Its partitioned reflection feature interaction (PRFI) mechanism models radiative coupling among regions using regional feature aggregation, learnable reflection weights, and emissivity modulation. A radiometric decoder further accounts for effective emissivity, reflected radiation, and ball screw viewing angle to retrieve full-field temperatures. A physics-informed loss combines contact measurement supervision, augmented measurement supervision, and radiometric observation consistency to constrain learning under sparse measurements. Experimental results show that PG-UNet achieves an average root mean square error (RMSE) of 0.691 °C and mean absolute error (MAE) of 0.571 °C in temperature calibration. For thermal error prediction, calibrated thermal images yield an average RMSE of 3.09 μm and MAE of 2.67 μm, reducing errors by 58.40% and 60.05%, respectively, compared with uncalibrated images. These results demonstrate that PG-UNet improves infrared temperature calibration accuracy and provides reliable temperature inputs for thermal error prediction.

## 1. Introduction

During the operation of computer numerical control (CNC) machine tools, key components such as motors, bearings, and ball screws continuously generate heat, inducing structural temperature variations and thermal deformations that degrade machining accuracy and positioning stability [1, 2]. Particularly under prolonged, high-feed-rate operating conditions, sustained heat accumulation causes uneven temperature rises across components and gives rise to spatially non-uniform thermal states. Accurately acquiring temperature information from these critical components is therefore fundamental to analyzing machine tool thermal behavior, establishing thermal error prediction models, and implementing effective thermal error compensation [3, 4].

Currently, temperature measurement in machine tools primarily relies on contact temperature sensors and infrared thermography [5, 6]. Contact sensors provide high local accuracy at designated locations, but constrained by mounting space, installation layout, and moving components, they can typically be deployed only at a sparse set of critical points and cannot capture full-field temperature distributions [7, 8]. In contrast, infrared thermography offers non-contact, full-field surface temperature measurements within the field of view, facilitating spatial temperature field analysis and thermal state monitoring. Nevertheless, the apparent temperature captured by an infrared camera is jointly governed by target surface emissivity and reflected radiation from the surroundings, and thus does not directly equate to the true surface temperature [9]. Without proper radiometric calibration, applying a uniform emissivity parameter to complex multi-component structures inevitably introduces substantial measurement bias.

In a CNC machine tool feed system, the thermal state is governed not only by frictional heat generation within the ball screw itself, but also by heat generated by the drive motor and conducted through the bearing support assembly [10, 11]. Specifically, the motor acts as a primary heat source, the bearing housing reflects the thermal rise at the support end, and the ball screw serves as the critical transmission element that directly governs axial thermal elongation and positioning accuracy. Simultaneously acquiring the temperature distributions of these components is thus essential for comprehensively characterizing the spatial thermal behavior of the feed system. However, the motor housing, bearing housing, and ball screw differ markedly in material composition and surface treatment, yielding distinct emissivity ranges as listed in Table 1. Although previous studies have employed infrared thermography to measure ball screw surface temperatures for thermal characterization and thermal error modeling, most efforts have focused on localized correction of a single component or relied on a uniform emissivity assumption. Within a multi-component field of view encompassing the motor housing, bearing housing, flange, and ball screw, the cylindrical geometry of the ball screw causes its effective emissivity to vary spatially with the viewing angle, while intricate mutual reflection coupling arises among adjacent surfaces. Single-component corrections or fixed-emissivity assumptions are therefore insufficient to capture these spatially non-uniform radiative variations, underscoring the need for systematic infrared temperature field calibration that jointly accounts for multi-material emissivity disparities, curved-surface angular dependence, and inter-region reflected radiation.

Table 1. Theoretical emissivity at different positions of the feed system.

| Component | Surface material | Reference emissivity | Reference |
| --- | --- | --- | --- |
| Motor | Gray-painted aluminum alloy | 0.95 | [12] |
| Ball screw | Bearing steel with oil | 0.77-0.8 | [13] |
| Bearing housing | Gray cast iron | 0.6 | [14] |

Existing methods for mitigating radiometric errors in infrared thermography broadly consist of physics-based radiometric parameter calibration and learning-based temperature compensation [15, 16]. In the former category, analytical relationships between radiometric observations and true temperatures are formulated by calibrating target surface emissivity and ambient reflected radiation parameters [8, 17]. Specifically, analytical emissivity models based on detector spectral response and directional emissivity formulations have been developed to correct measurement bias on metallic and curved cylindrical surfaces [18, 19]. To handle multi-material scenes, semantic segmentation has also been combined with pre-calibrated or lookup-table emissivities for pixel-wise analytical temperature correction [12, 20]. Although physically grounded, such models still rely on static emissivities or single-surface assumptions, making them difficult to apply directly to complex machine tool assemblies where spatially varying emissivity, viewing angle effects, and inter-region reflections are tightly coupled. Recently, deep learning approaches have been increasingly adopted for infrared temperature calibration owing to their strong nonlinear representation capabilities, establishing mappings from apparent to true temperatures by extracting spatial features from thermal images and fusing auxiliary measurements [12, 21]. Specifically, convolutional neural networks with regression heads and emissivity-aware enhancement networks using statistical distribution alignment have been applied to compensate for temperature bias across single or dual materials [22, 23]. More recently, physics-guided neural networks have embedded heat conduction constraints or combined physical feature engineering with 3D viewing angles to suppress external radiation interference and angular attenuation [24, 25]. Nonetheless, existing learning-based approaches still suffer from two main limitations in multi-component feed systems. First, most networks rely on local image feature learning, single-material formulations, or uniform-temperature assumptions across regions, and fail to explicitly model reflected radiation interactions across distinct component surfaces. Second, because pixel-wise true temperature labels are difficult to obtain on moving ball screws and complex assemblies, model training typically relies on sparse contact measurements. Under such sparse supervision, purely data-driven mappings cannot guarantee radiometric consistency across unmeasured regions, while existing physics-guided models focused on heat conduction or single-surface attenuation do not directly enforce multi-region radiometric observation consistency. Consequently, deeply integrating physical radiation mechanisms with data-driven modeling to accurately characterize non-uniform radiative properties and reflection coupling across regions under sparse supervision remains an open challenge for improving infrared temperature field calibration in machine tools.

To address these challenges, this study proposes a physics-guided infrared temperature field calibration method, termed physics-guided U-Net (PG-UNet), which integrates Partitioned Reflection Feature Interaction (PRFI) with radiometric physical constraints. Using registered multi-component masks, thermal radiative features, and viewing angle information as inputs, the proposed framework combines deep feature extraction with a partitioned radiometric model to reconstruct accurate full-field temperatures under sparse contact supervision, providing reliable thermal inputs for downstream thermal error prediction.

Therefore, the main contributions of this work are summarized as follows:

(1) A PRFI mechanism is proposed, which leverages region-wise feature aggregation, learnable reflection weights, and emissivity modulation to establish explicit feature associations across different component surfaces, thereby enhancing the capability of the network to represent spatially non-uniform radiative characteristics in multi-material structures.

(2) A physics-guided radiometric correction and temperature retrieval method is developed that maps the radiation correction prior predicted by the network back to the original pixel grid and integrates effective emissivity accounting for ball screw viewing angle variations, reflected radiation among regions, and raw radiometric observations via pixel-wise regularized least squares estimation to achieve high-precision temperature field recovery at native resolution.

(3) A physics-informed loss function is designed to combine measurement supervision, augmented measurement supervision, and a radiometric consistency constraint. Under sparse contact measurements, this formulation effectively coordinates data supervision with physical radiation laws, improving calibration accuracy and stability across different operating conditions and significantly enhancing thermal error prediction performance.

The remainder of this paper is organized as follows. Section 2 details the theoretical formulation and implementation of the proposed PG-UNet method. Section 3 validates the temperature field calibration performance and its improvement on downstream thermal error prediction through machine tool experiments under multiple operating conditions. Finally, Section 4 summarizes the main conclusions.

## 2. Methodology

### 2.1 Overall framework of PG-UNet

PG-UNet calibrates the infrared temperature field of a machine tool feed system by combining PRFI with radiometric physical constraints. The overall framework is illustrated in Fig. 1. The Segment Anything Model (SAM) [26] assists the segmentation of visible images, after which the component contours and assembly interfaces are inspected and refined. Image registration maps the resulting masks onto the thermal images. The masks distinguish the motor housing, bearing housing, ball screw, cover plate, and flange surfaces, providing a common spatial basis for emissivity modeling, regional feature aggregation, and radiometric correction.

Apparent temperatures are first transformed into equivalent radiance coordinates. Current and historical radiance maps, regional masks, and ball screw viewing angle features then form the network input. PRFI introduces explicit interactions among surface regions into the shallow image features. A U-Net++ backbone processes these features through multi-scale encoding, decoding, and nested skip connections to predict an emitted-radiance correction map. The backbone uses a two-dimensional adaptation of MedNeXt-style residual blocks with global response normalization. Finally, the predicted correction is mapped to the native pixel grid, where effective emissivity, inter-region reflected radiation, and the original radiometric observations are combined through pixel-wise regularized least squares estimation to retrieve the calibrated temperature field. Contact measurement supervision, augmented measurement supervision, and a radiometric consistency constraint jointly guide training.

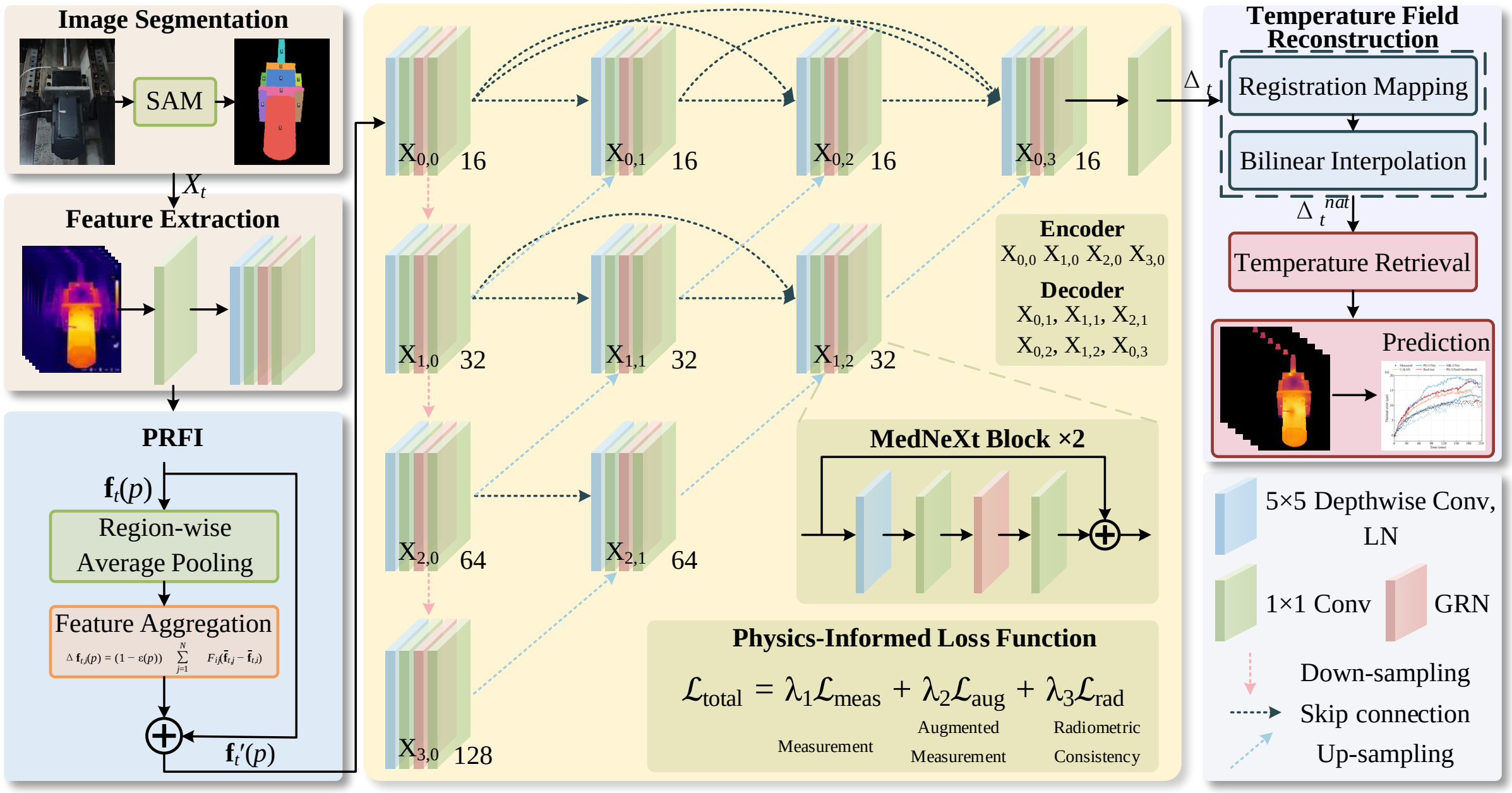

Fig. 1 Overall framework of PG-UNet.

## 2.2 Radiance coordinate transformation and input construction

Let $T_t^{\text{app}}(x)$ denote the apparent temperature at native-image pixel $x$ and acquisition time $t$, expressed in degrees Celsius. The superscript app identifies the apparent temperature reported by the camera. The reference absolute temperature is $T_0$. The camera emissivity setting is $\varepsilon_{\text{c}}$. The temperature offset $T_{\text{off}}$ converts degrees Celsius to kelvin. The equivalent observed-radiance coordinate $L_t$ is defined by Eq. (1).

$$L_t(x) = \frac{\varepsilon_{\text{c}} T_0}{4} \left[ \left( \frac{T_t^{\text{app}}(x) + T_{\text{off}}}{T_0} \right)^4 - 1 \right] \tag{1}$$

The transformation centers the radiance coordinate at the reference temperature and scales the fourth-power temperature relation. Thus, $L_t$ has units of kelvin in this equivalent coordinate system, while $\varepsilon_{\mathrm{c}}$ is dimensionless. All subsequent radiance quantities use the same coordinate convention. These quantities describe the radiometric model and are distinguished from temperatures reported in degrees Celsius.

Each frame is registered to a common grid and spatially downsampled by block averaging. The resulting radiance map is denoted by $\ell_t$, and $p$ identifies a pixel on this common grid. Let $N$ be the number of surface regions, with $\Omega_i$ and $M_i$ denoting the pixel set and binary mask of region $i$, respectively. The region indices $i$ and $j$ identify the receiving region and a contributing region when radiative interactions are considered. A mask equals unity inside its region and zero outside. The masks define spatial regions, whereas an emissivity group specifies which regions share an emissivity parameter. This distinction is retained in the grouping sensitivity analysis.

A background reference $B_t$ is obtained by taking the median radiance within each background window and then the median across windows. The selected historical radiance maps are denoted by $\ell_{t_1},\ldots,\ell_{t_K}$, where $t_k$ denotes the acquisition time of a selected historical frame and $K$ is the number of historical frames. In this subsection, $k$ indexes the selected historical frames. The temporal difference quotients $D_{t,1},\ldots,D_{t,K}$ are the differences between the current and corresponding historical radiance maps divided by their actual elapsed times. The historical maps and difference quotients follow the same frame order. The radiance feature tensor $\mathbf{H}_t$ collects these quantities together with the current radiance map and its background-referenced counterpart in Eq. (2). Elapsed-time differences used in the temporal difference quotients are evaluated in minutes. The radiance-map channels consequently have units of kelvin, whereas the difference-quotient channels have units of kelvin per minute.

$$\mathbf{H}_t = [\ell_t, \ell_t - B_t, \ell_{t_1}, \ldots, \ell_{t_K}, D_{t,1}, \ldots, D_{t,K}] \tag{2}$$

The root mean square of the current and selected historical radiance maps defines the frame-dependent scale $s_t$. The normalization factor satisfies $d_t = s_t$ when the scale is positive and $d_t = 1$ when the scale vanishes. The network input tensor $\mathbf{X}_t$ concatenates the normalized radiance features, the viewing-angle cosine map $\mu$, the regional masks, and their scale-reference channels as shown in Eq. (3). Division in Eq. (3) uses the numerical value of the root mean square expressed in kelvin. The resulting radiance channels are dimensionless, the normalized difference-quotient channels retain units of inverse minutes, and the inverse-scale mask channels have units of inverse kelvin. These fixed channel units specify the numerical input convention used by the network.

$$\mathbf{X}_t = \mathrm{Concat}\left[\frac{\mathbf{H}_t}{d_t}, \mu, M_1, \ldots, M_N, \frac{M_1}{d_t}, \ldots, \frac{M_N}{d_t}\right] \tag{3}$$

The inverse-scale mask channels expose the inverse frame scale within each surface region. Together with the output rescaling, they allow the backbone to represent additive radiance corrections as well as corrections that vary with the input amplitude.

## 2.3 PG-UNet architecture with PRFI

### 2.3.1 Effective emissivity and reflection weights

The visible ball screw surface is approximated by a cylinder. For a ball screw pixel $p$ on the common grid, $\xi\left(p\right)$ is the transverse distance from the projected centerline divided by the projected half-width at that image row. The viewing angle $\theta(p)$ is the angle between the camera line of sight and the local surface normal. The geometric features are defined by $\mu\left(p\right)=\cos\theta\left(p\right)=\sqrt{1-\xi(p)^2},\quad q\left(p\right)=1-\mu\left(p\right)$. Here, $\mu$ is the viewing-angle cosine map, and $q(p)$ is its complementary feature.

The complementary feature $q(p)$ expresses departure from a normal view. For regions other than the ball screw, $\mu$ is set to unity. A learnable emissivity parameter $a_i$ represents the baseline response of region $i$, and regions belonging to the same emissivity group share this parameter. The angular coefficients $\alpha_1,\alpha_2$ control the linear and quadratic contributions of the complementary cosine feature, respectively. Together, these parameters determine the pixel-wise effective emissivity $\varepsilon(p)$ in Eq. (4).

$$\varepsilon\left(p\right)=\sigma\left[a_i+1_{i=i_{\mathrm{s}}}\left(\alpha_1 q\left(p\right)+\alpha_2 q(p)^2\right)\right],\qquad p\in\Omega_i \tag{4}$$

The logistic sigmoid function $\sigma$ maps the parameterized response into the admissible emissivity interval. The index $i_{\mathrm{s}}$ identifies the ball screw region. The indicator in Eq. (4) equals unity for that region and zero for the other regions, so the angular correction acts only on the ball screw. The parameters $a_i,\alpha_1,\alpha_2$ are shared across frames. Effective emissivity is used here as a parameter of the calibration model rather than as an independently measured material property.

The reflection weight $F_{ij}$ describes the effective contribution of outgoing radiance from region $j$ to the incident radiance on region $i$. The additional source index $j=0$ represents the environment. A masked softmax produces weights satisfying $F_{ij}\geq 0,\qquad F_{ii}=0,\qquad \sum_{j=0}^{N} F_{ij}=1$, which enforces nonnegative normalized source contributions and excludes self-interaction.

The weights are shared across frames and learned jointly with the network. They are effective radiometric mixing weights, rather than geometric view factors determined from a complete three-dimensional surface model. The environment term is represented by zero in the centered radiance coordinate system.

### 2.3.2 PRFI and multi-scale feature extraction

The backbone adopts the nested skip connections of U-Net++ [27]. Its encoder and decoder nodes use two-dimensional MedNeXt-style residual processing [28], including depthwise convolution, channel expansion and projection, and global response normalization [29]. Strided convolution reduces spatial resolution in the encoder. Bilinear interpolation and pointwise projection align deeper features with the corresponding decoder scale before concatenation. This construction combines local spatial processing with multi-scale feature fusion without fixing the formulation to a particular channel configuration or network depth.

PRFI acts on the shallow features before subsequent multi-scale processing. The architecture of the proposed PRFI is illustrated in Fig. 2. Let $\mathbf{f}_t(p)$ denote the shallow feature vector at pixel $p$. Regional average pooling yields

$$\overline{\mathbf{f}}_{t,i} = \frac{1}{|\Omega_i|} \sum_{p \in \Omega_i} \mathbf{f}_t(p) \tag{5}$$

where $|\Omega_i|$ is the number of pixels in region $i$, and $\overline{\mathbf{f}}_{t,i}$ is its average feature vector. The same regions and reflection weights used in the radiometric model also define the feature interaction. For $p \in \Omega_i$, the prime in Eq. (6) identifies the feature vector after the PRFI update.

$$\mathbf{f}_t'(p) = \mathbf{f}_t(p) + \left(1 - \varepsilon(p)\right) \sum_{j=1}^{N} F_{ij} \left(\overline{\mathbf{f}}_{t,j} - \overline{\mathbf{f}}_{t,i}\right) \tag{6}$$

The reflection weights determine the contributions from other regions, while the surface reflectivity $1 - \varepsilon(p)$ modulates their influence on the local feature. Using regional feature differences makes the interaction vanish when the connected regions have identical average features. PRFI therefore provides a physically parameterized route for cross-region information exchange. Its physical consistency is subsequently constrained through radiance reconstruction.

The updated shallow features form the first backbone node $\mathbf{X}_{0,0}$. Let $\mathbf{X}_{i,j}$ denote a nested node indexed by spatial scale and fusion stage. Within the backbone notation, $i$ indexes spatial scale and $j$ indexes fusion stage. These local network indices are distinct from the surface-region indices used in the radiometric model. The finest spatial scale and initial fusion stage have index zero. The operator $\mathcal{U}_{i,j}$ performs upsampling and channel projection, while $\mathcal{C}_{i,j}$ fuses the concatenated features through convolution and residual processing, as expressed in Eq. (7).

$$\mathbf{X}_{i,j} = \mathcal{C}_{i,j}\left(\left[\mathbf{X}_{i,0}, \ldots, \mathbf{X}_{i,j-1}, \mathcal{U}_{i,j}\left(\mathbf{X}_{i+1,j-1}\right)\right]\right) \tag{7}$$

Let $J$ identify the final fusion stage at the finest scale. The single-channel output head $\mathcal{H}$ maps $\mathbf{X}_{0,J}$ to a normalized emitted-radiance correction. Multiplication by the frame-dependent scale restores the correction map as $\Delta_t = s_t \mathcal{H}\left(\mathbf{X}_{0,J}\right)$, where $\Delta_t$ is expressed in the equivalent radiance coordinate.

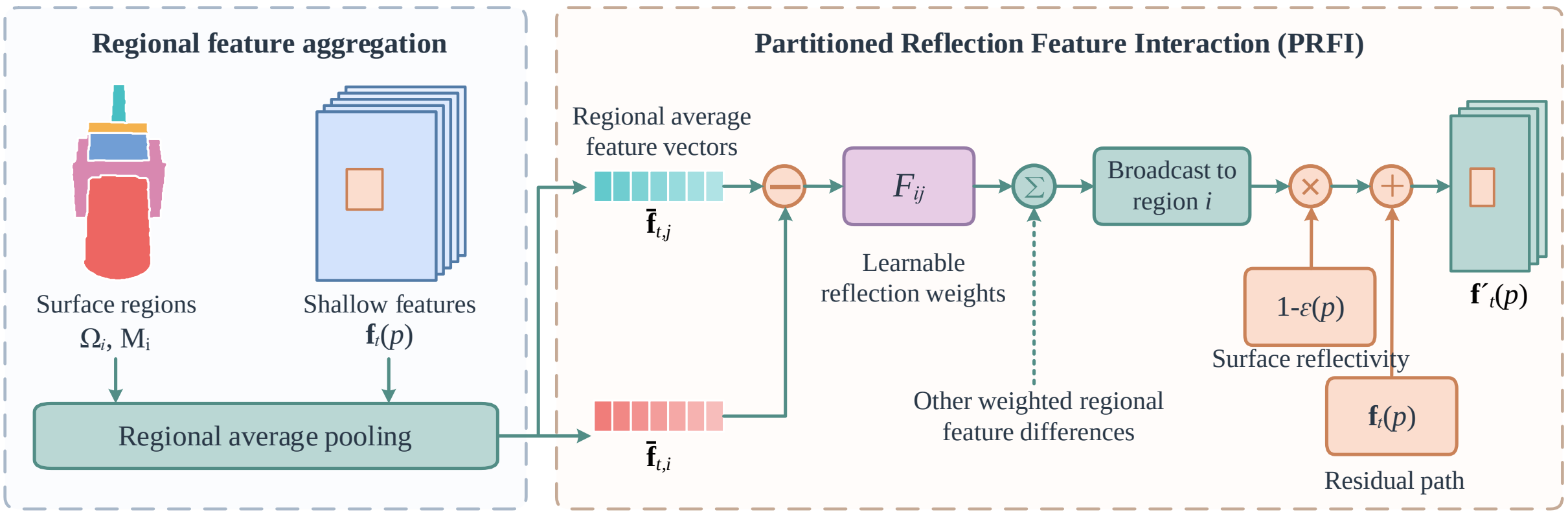

Fig. 2 Architecture of PRFI.

## 2.4 Radiometric consistency constraint

The initial emitted-radiance estimate on the common grid is obtained by adding the network correction to the camera-emissivity-adjusted radiance as $U_t^{\mathrm{low}}(p) = \ell_t(p)/\varepsilon_{\mathrm{c}} + \Delta_t(p)$. The symbol U denotes the emitted-radiance estimate, and the superscript low identifies quantities on the common reduced-resolution grid.

Under a diffuse-gray approximation, the outgoing radiance of a surface combines its emitted contribution with the reflected part of the incident radiance [9]. Let $J_{t,i}$ denote the average outgoing radiance from region $i$ at time $t$. This regional radiance is distinct from the unindexed final-stage index $J$ used in the backbone. The operator $\langle \cdot \rangle_{\Omega_i}$ denotes averaging over the pixels of that region. The coupled regional radiometric model is given in Eq. (8).

$$J_{t,i} = \langle \varepsilon U_t^{\mathrm{low}} \rangle_{\Omega_i} + \langle 1-\varepsilon \rangle_{\Omega_i} \sum_{j=1}^{N} F_{ij} J_{t,j}, \qquad i = 1,\ldots,N \tag{8}$$

Solving the coupled equations provides the outgoing radiances used to reconstruct the camera observation. For $p \in \Omega_i$, the radiance reconstruction residual $r_t(p)$ is the observed common-grid radiance minus its reconstruction from emitted and reflected components, as defined in Eq. (9).

$$r_t(p) = \ell_t(p) - \left[ \varepsilon(p) U_t^{\mathrm{low}}(p) + \left(1-\varepsilon(p)\right) \sum_{j=1}^{N} F_{ij} J_{t,j} \right] \tag{9}$$

A frame may contain an additive radiometric offset shared across its regions. The common offset $b_t$ is estimated by averaging the regional mean reconstruction residuals with equal regional weights. The radiometric consistency loss in Eq. (10) penalizes the remaining residual after this common offset is removed.

$$\begin{gathered} b_t = \frac{1}{N} \sum_{i=1}^{N} \langle r_t \rangle_{\Omega_i} \\ \mathcal{L}_{\mathrm{rad}} = \frac{1}{|\mathcal{B}|} \sum_{t \in \mathcal{B}} \frac{1}{N} \sum_{i=1}^{N} \langle (r_t - b_t)^2 \rangle_{\Omega_i} \end{gathered} \tag{10}$$

The set $\mathcal{B}$ contains the original and augmented sample indices used to evaluate the constraint, with augmentation described in Section 2.6. This sample set is distinct from the scalar background reference $B_t$. Computing the mean squared residual within each region before averaging across regions prevents large surfaces from dominating the loss. The constraint acts on the emitted-radiance estimate and reconstructed observation over the regional masks, including pixels without contact measurements. It supplements sparse temperature supervision and does not provide independent temperature labels for unmeasured pixels.

## 2.5 Temperature retrieval on the native pixel grid

The predicted correction $\Delta_t$ is mapped back to the native pixel grid through the registration transform and bilinear interpolation, yielding $\Delta_t^{\mathrm{nat}}$. The superscript nat identifies quantities on the original camera pixel grid. The native-grid emitted-radiance prior $U_t(x)$ combines this correction with the native observed radiance according to Eq. (11).

$$U_t\left(x\right)=\frac{L_t\left(x\right)}{\varepsilon_{\mathrm{c}}}+\Delta_t^{\mathrm{nat}}\left(x\right) \tag{11}$$

Let $\overline{L}_{t,j}^{\mathrm{nat}}$ denote the average observed radiance of region $j$ on the native grid. The incident-radiance estimate $G_{t,i}$ represents the combined contribution from the other regions to region $i$ at time $t$. It is calculated using the learned reflection weights and the common frame offset in Eq. (12). Equation (8) provides a model-based estimate of regional outgoing radiance on the common grid. In contrast, Eq. (12) uses the bias-corrected native regional observation as an observation-based estimate of that same quantity. Averaging Eq. (9) over a region and applying Eq. (8) shows that the regional observed radiance minus the common offset differs from the model-based outgoing radiance by the centered regional mean residual. Agreement across the two grids therefore requires compatible regional averaging and small centered regional residuals. Equation (12) adopts this observation-based approximation for native-grid decoding.

$$G_{t,i}=\sum_{j=1}^{N}F_{ij}\left(\overline{L}_{t,j}^{\mathrm{nat}}-b_t\right) \tag{12}$$

For ball screw pixels, effective emissivity is averaged over Gaussian quadrature locations across the transverse pixel extent to account for within-pixel viewing-angle variation. The resulting native-pixel effective emissivity is $\varepsilon_x$. For pixel $x$ in region $i$, the radiometric observation and the emitted-radiance prior are combined through the regularized least squares problem in Eq. (13).

$$\hat{E}_t\left(x\right)=\underset{E}{\operatorname{argmin}}\left\{\left[L_t\left(x\right)-b_t-\varepsilon_x E-\left(1-\varepsilon_x\right)G_{t,i}\right]^2+\left[E-U_t\left(x\right)\right]^2\right\} \tag{13}$$

where $E$ is the unknown equivalent emitted radiance at the native pixel, and $\hat{E}_t\left(x\right)$ is its estimated value. Both residuals are expressed in kelvin and have fixed unit weights. The resulting denominator in Eq. (14) is one plus squared emissivity, so the solution approaches the network prior as emissivity tends to zero.

These decoder weights are independent of the training-loss weights in Section 2.6.

$$\hat{E}_t(x) = U_t(x) + \frac{\varepsilon_x}{1+\varepsilon_x^2}\left[L_t(x) - b_t - \varepsilon_x U_t(x) - (1-\varepsilon_x)G_{t,i}\right] \tag{14}$$

The estimated emitted radiance is converted back to the calibrated temperature using Eq. (15).

$$\hat{T}_t(x) = T_0\left(1 + \frac{4\hat{E}_t(x)}{T_0}\right)^{1/4} - T_{\text{off}} \tag{15}$$

The retrieved temperature $\hat{T}_t(x)$ is the estimated calibrated temperature at native pixel $x$ and time $t$, expressed in degrees Celsius. The real-valued inverse requires $1 + 4\hat{E}_t(x)/T_0 > 0$. Because native radiometric observations enter the pixel-wise estimation, pixels within the same surface region can retain different temperature estimates. Effective emissivity controls the partition between emission and reflection, the angular model modifies this partition across the ball screw, and the reflected-radiance term accounts for contributions from other regions. The least squares problem defines the radiometric decoding operation. The training objective is specified separately below.

## 2.6 Measurement supervision and physics-informed loss

The contact measurement locations on the motor housing, bearing housing, and ball screw are registered to the corresponding thermal images. A local neighborhood around each registered location is used to extract the median calibrated temperature. Let $\hat{T}_{s,k,t}$ denote this predicted measurement-point temperature for training data group $s$, measurement point $k$, and acquisition time $t$. In this subsection, the index $k$ identifies a measurement point rather than a historical frame, and the data-group index $s$ is distinct from the radiance scale $s_t$. The paired temperature reference is $T_{s,k,t}^{\text{ref}}$. The set $\mathcal{I}_{s,k}$ contains the acquisition indices with valid image-reference pairs for that group and measurement point. Let $P$ denote the number of supervised measurement points and $\mathcal{S}$ the set of training data groups.

The measurement supervision loss in Eq. (16) first averages the squared temperature errors over valid acquisition indices for each measurement point, then averages across measurement points and training data groups.

$$\mathcal{L}_{\text{meas}} = \frac{1}{|\mathcal{S}|}\sum_{s\in\mathcal{S}}\frac{1}{P}\sum_{k=1}^{P}\frac{1}{|\mathcal{I}_{s,k}|}\sum_{t\in\mathcal{I}_{s,k}}(\hat{T}_{s,k,t} - T_{s,k,t}^{\text{ref}})^2 \tag{16}$$

The cardinality of $\mathcal{S}$ is the number of training data groups, and the cardinality of $\mathcal{I}_{s,k}$ is the number of valid paired reference records for a group and measurement point. This averaging gives equal weight to the supervised components even when their numbers of reference samples differ.

Augmented measurement supervision addresses common additive changes in the radiometric observation. The same additive perturbation is applied to the current radiance map, historical maps, and native-grid observations used in decoding. Its amplitude is determined from the variation of the background reference radiance. The original paired temperature reference is retained so that the network and radiometric decoder learn to recover the same temperature under the perturbed observation.

Let $\hat{T}_{k,t}^{\mathrm{aug}}$ denote the measurement-point temperature predicted for an augmented sample. The superscript aug identifies a quantity associated with the perturbed input. The set $\mathcal{I}_k^{\mathrm{aug}}$ contains the valid augmented reference indices pooled from the training groups, and its cardinality is the number of such records for measurement point $k$. The reference temperature paired with the same record in Eq. (17) retains its unperturbed value. Its indices identify the measurement point and the pooled acquisition record. The augmented measurement supervision loss is defined in Eq. (17), with aug identifying augmented supervision.

$$\mathcal{L}_{\mathrm{aug}} = \frac{1}{P}\sum_{k=1}^{P}\frac{1}{\left|\mathcal{I}_k^{\mathrm{aug}}\right|}\sum_{t\in\mathcal{I}_k^{\mathrm{aug}}}(\hat{T}_{k,t}^{\mathrm{aug}} - T_{k,t}^{\mathrm{ref}})^2 \tag{17}$$

The total training loss in Eq. (18) combines measurement supervision, augmented measurement supervision, and radiometric consistency.

$$\mathcal{L}_{\mathrm{total}} = \lambda_1\mathcal{L}_{\mathrm{meas}} + \lambda_2\mathcal{L}_{\mathrm{aug}} + \lambda_3\mathcal{L}_{\mathrm{rad}} \tag{18}$$

The nonnegative coefficients $\lambda_1$, $\lambda_2$, and $\lambda_3$ weight measurement supervision, augmented measurement supervision, and radiometric consistency, respectively. The measurement supervision terms constrain local temperature accuracy, whereas the radiometric consistency constraint couples the emitted-radiance estimate to regional effective emissivity and inter-region reflected radiation. Together with PRFI, this objective links surface-aware feature learning to pixel-wise radiometric decoding. Calibration accuracy is evaluated using temperature errors at measurement points. Radiometric consistency across the masks is treated as a complementary physical constraint.

# 3. Experimental study and verification

## 3.1 Experimental setup

Experimental tests are conducted on the X-axis feed system of an MVC850L vertical machining center with a travel stroke of 800 mm and a maximum feed rate of 10 m/min. An operating travel range from 400 to 600 mm is selected under four constant feed rates of 2, 4, 6, and 8 m/min, denoted sequentially as operating conditions C1 to C4, with each test lasting 210 min. All experiments are carried out in a temperature-controlled workshop where the ambient temperature is maintained at 21.5 ± 0.5 °C.

To acquire full-field thermal distributions, local contact temperatures, and thermal deformation, a multi-sensor measurement system is configured, as illustrated in Fig. 3. A FLUKE TC03A infrared thermal camera captures the surface temperature field, calibrated with respect to the motor surface by setting its emissivity parameter to 0.85. For contact temperature measurements, PT100 sensors monitor the motor housing and bearing housing, while a handheld thermocouple measures the ball screw surface temperature. Meanwhile, a ZH3010 displacement sensor records the thermal error at the end of the ball screw. The FLUKE TC03A infrared camera recorded thermal images at nominal 1 min intervals. The PT100 temperature and displacement signals were acquired at 1 Hz via RS485 and the NI 6363 data acquisition card, respectively, whereas the ball screw surface temperature was measured using a handheld thermocouple at 15 min intervals. Fig. 4 presents the visible image and corresponding infrared thermal image of the measured components, showing the spatial arrangement of the motor housing, flange, cover plate, bearing housing, and ball screw alongside the attachment positions of the PT100 sensors.

To evaluate model generalization across different feed rates and prevent data leakage, a leave-one-out cross-validation (LOOCV) strategy across the operating conditions is adopted for dataset partitioning. To ensure a fair comparison, the proposed method and all comparative models are trained and evaluated under identical data splits, input preprocessing pipelines, and evaluation metrics.

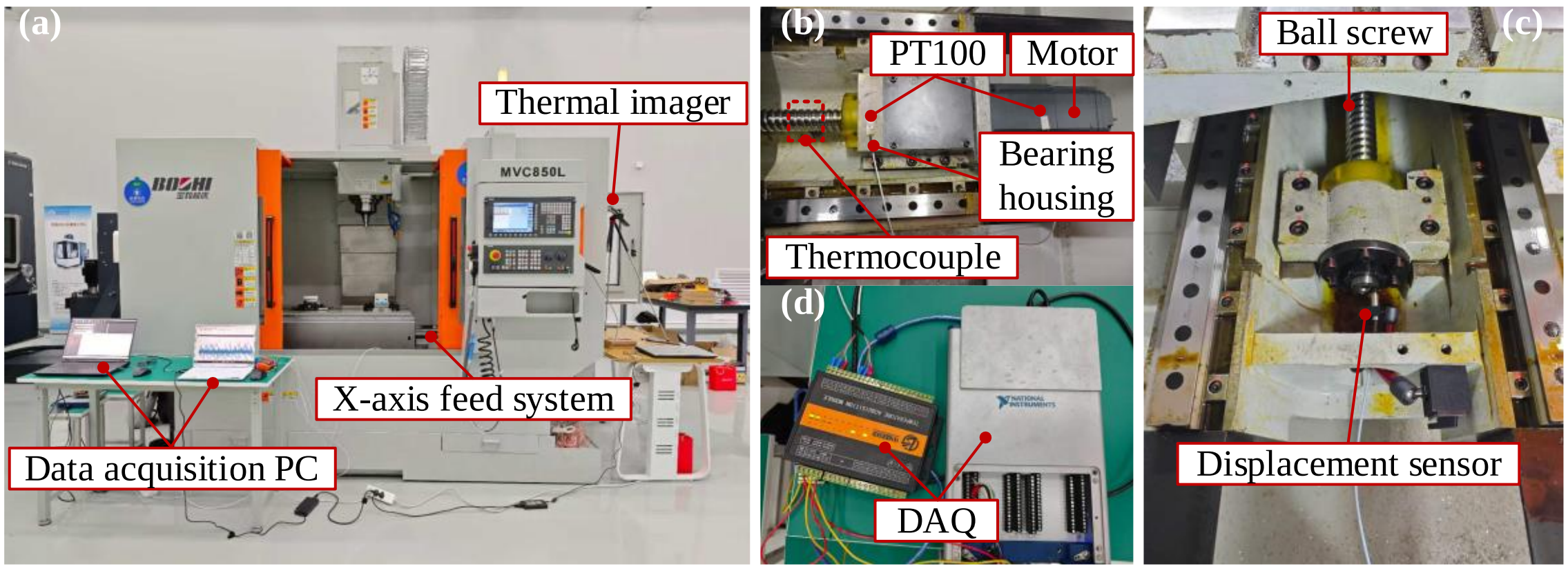

Fig. 3 Experimental setup and measurement system.

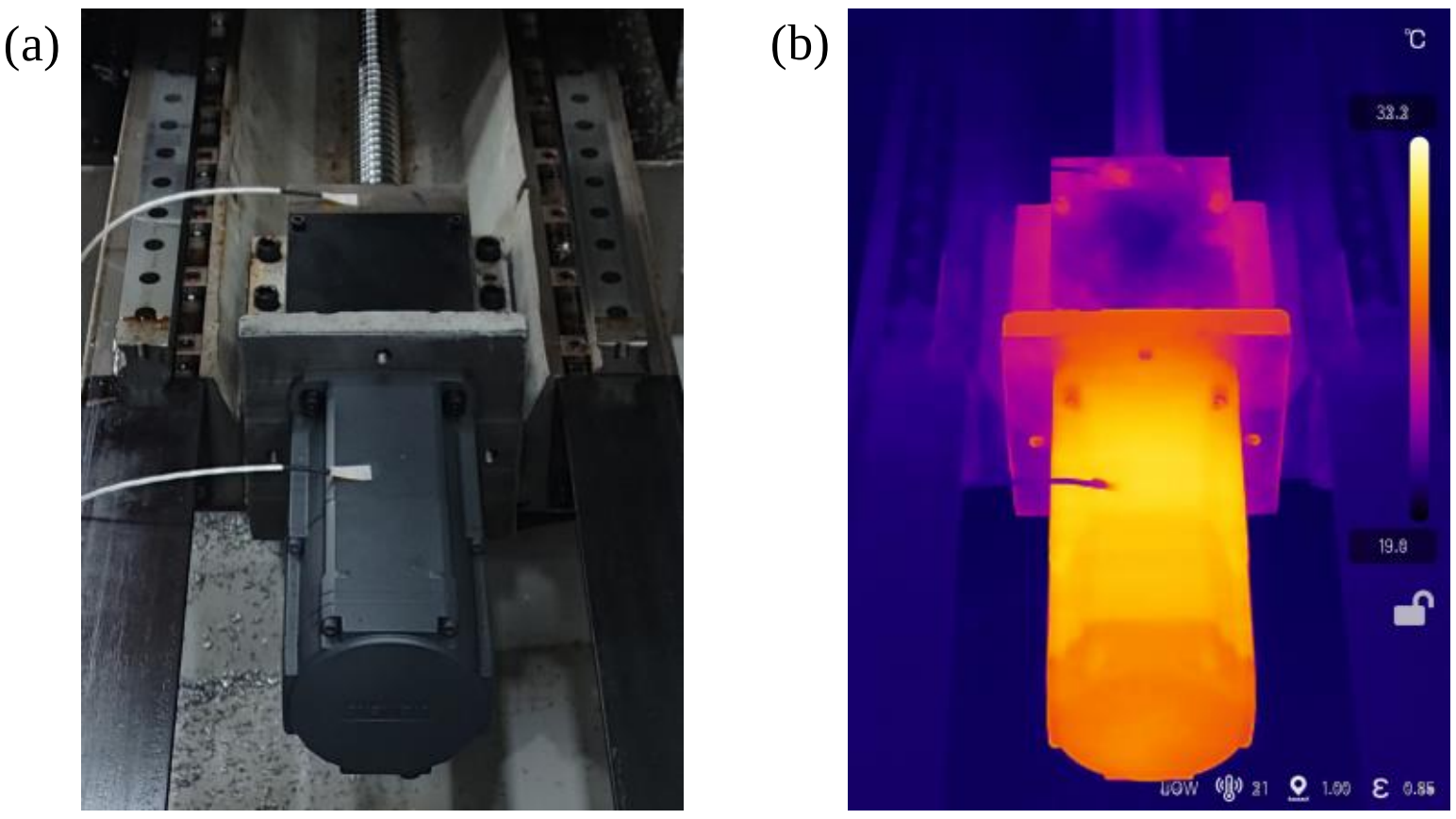

Fig. 4 Photograph of the measured components. (a) Visible image; (b) Infrared thermal image.

## 3.2 Sensitivity analysis

In complex machine tool assemblies, variations in material composition, surface roughness, and coatings cause noticeable radiative differences among components. Even within an individual component, surfaces with differing orientations exhibit distinct effective radiative properties owing to local surface conditions and relative proximity to surrounding heat sources. While coarser emissivity parameter sharing reduces model complexity, it may fail to capture localized radiative variations. Conversely, finer spatial partitioning strengthens the representation of spatially non-uniform radiative behavior. Therefore, a sensitivity analysis is conducted to evaluate the impact of emissivity grouping granularity on temperature field calibration accuracy and determine an appropriate partitioning scheme.

To establish the spatial regions for this investigation, SAM is first utilized to generate initial candidate masks from the visible images corresponding to the infrared thermal images. Accounting for structural junctions, local occlusions, and boundary adhesion among adjacent components, these initial masks are subsequently refined using component contours, assembly interfaces, and manual inspection. This procedure yields nine distinct region masks covering the motor housing, bearing housing, ball screw, cover plate, and the five visible surfaces of the flange. Through image registration, the refined masks are mapped onto the coordinate frame of the infrared thermal images, providing the spatial basis for regional feature extraction and emissivity modeling.

With the nine region masks kept unchanged, three controlled schemes comprising 5, 7, and 9 emissivity groups are constructed by changing only the parameter-sharing pattern across the flange, as illustrated in Fig. 5. Specifically, the 5-group scheme merges all five visible surfaces of the flange into a single shared emissivity group. The 7-group scheme isolates the central horizontal surface as a separate group while combining the upper-left and upper-right surfaces into one group and the lower-left and lower-right surfaces into another. By contrast, the 9-group scheme assigns an independent emissivity parameter to each of the five visible surfaces of the flange to individually characterize orientation-dependent radiative properties. Across all three configurations, the motor housing, bearing housing, ball screw, and cover plate retain independent emissivity parameters, isolating the effect of grouping granularity strictly within the flange region.

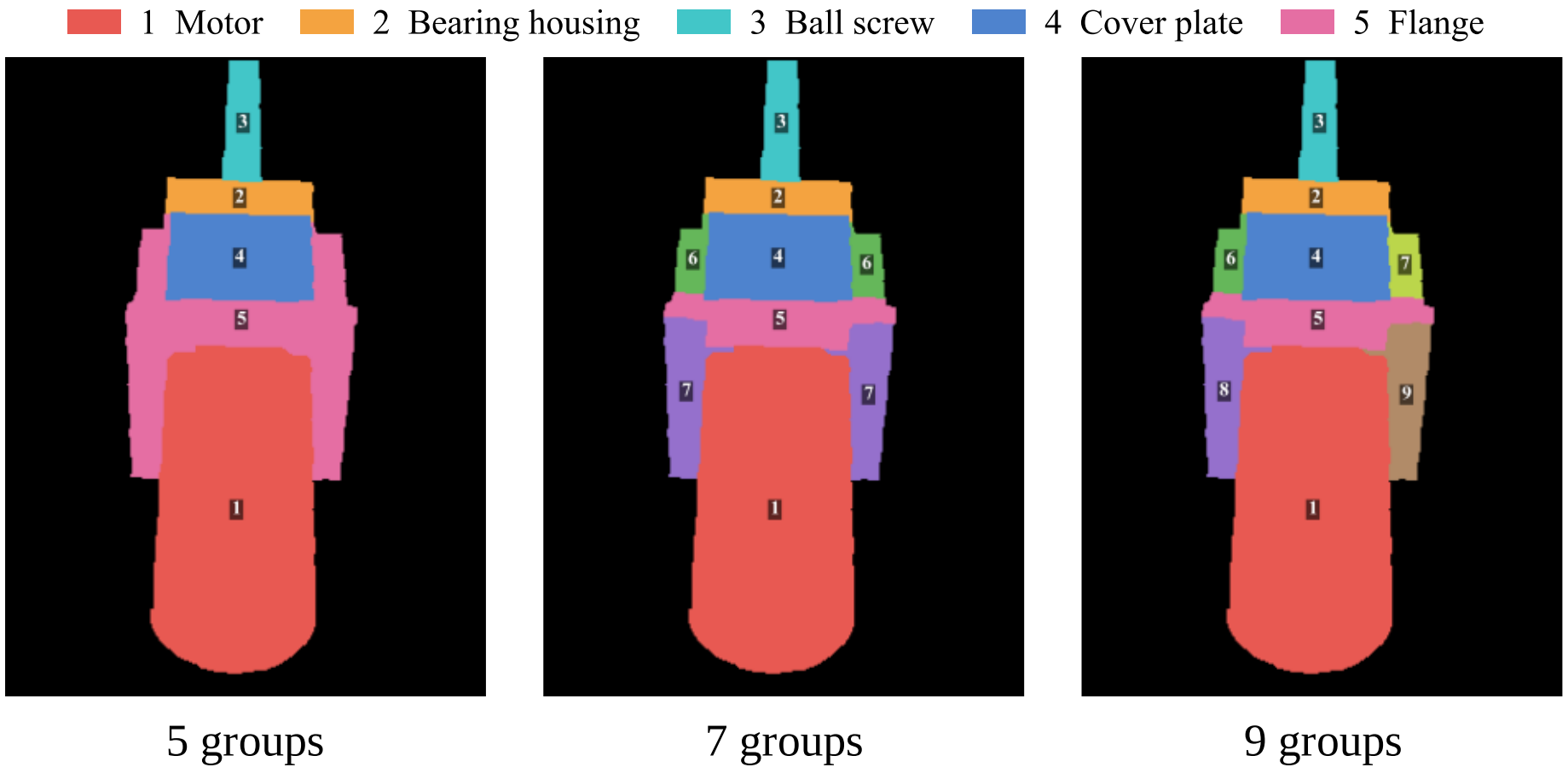

Fig. 5 Surface region assignments for different emissivity grouping schemes.

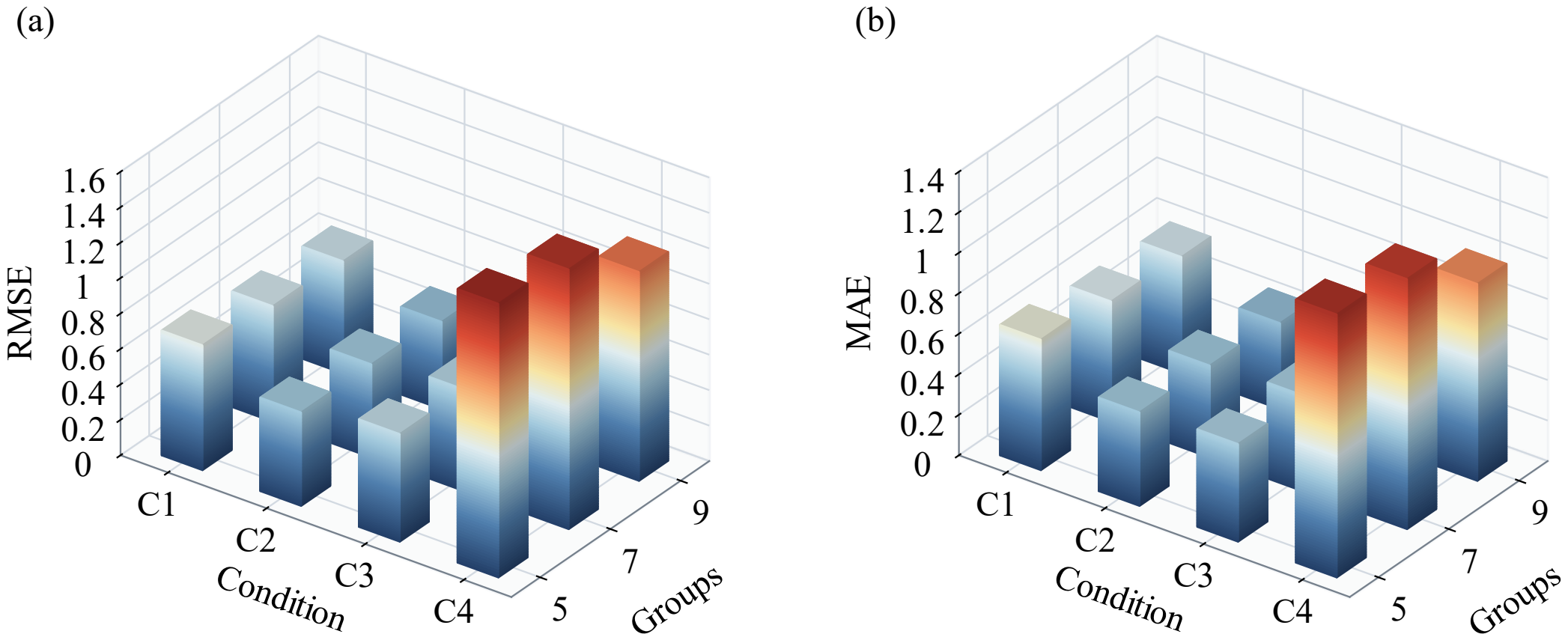

Fig. 6 Comparison of temperature calibration errors for different emissivity grouping schemes. (a) RMSE; (b) MAE.

Calibration performance is quantified using the root mean square error (RMSE) and mean absolute error (MAE), which measure the overall error magnitude and average deviation of temperature predictions, respectively. Fig. 6 compares the temperature calibration errors of the three grouping schemes across all operating conditions. Overall, the 9-group scheme demonstrates consistently strong calibration performance across the different operating conditions. By resolving the five visible flange surfaces into independent parameter groups, the 9-group configuration captures the spatially non-uniform radiative characteristics of complex machine tool structures more effectively than the 5-group and 7-group alternatives. Balancing calibration precision with regional radiative representational capacity across both RMSE and MAE metrics, the 9-group emissivity scheme is selected for all subsequent experiments.

### 3.3 Experimental validation

To evaluate the temperature calibration performance of PG-UNet, three representative U-Net-based architectures, namely MK-UNet [30], U-KAN [31], and ResUnet [32], are selected as comparative baselines. These models represent different feature extraction strategies. Specifically, MK-UNet uses multi-kernel convolutions to capture multi-scale spatial features, U-KAN incorporates learnable nonlinear functions to enhance feature representation, and ResUnet integrates residual learning into the encoder-decoder architecture to support feature propagation. Comparing these models under identical input configurations, data partitions, and evaluation protocols enables a fair assessment of the proposed PRFI module and radiometric physical constraints in improving infrared temperature calibration accuracy across different operating conditions. To compare the overall calibration performance, error samples collected across all four operating conditions are used to construct probability density distributions, as shown in Fig. 7. The error distribution of PG-UNet is tightly concentrated around zero with a narrow spread, demonstrating strong calibration consistency across different feed rates. In contrast, the prediction errors of MK-UNet, U-KAN, and ResUnet fluctuate significantly across operating conditions and time intervals, with large errors occurring during certain periods. Quantitatively, with equal weighting of the three components and four operating conditions, PG-UNet achieves an average RMSE of 0.691 °C and an average MAE of 0.571 °C. The corresponding average RMSE and MAE values are 1.822 °C and 1.338 °C for MK-UNet, 1.614 °C and 1.343 °C for U-KAN, and 1.771 °C and 1.484 °C for ResUnet. These results confirm that PG-UNet effectively reduces calibration errors and improves overall stability under varying operating conditions.

To further examine temperature prediction accuracy on critical components, the high-feed-rate condition C4 is selected to compare calibrated temperature curves against measurements at three representative points on the motor housing, bearing housing, and ball screw, as depicted in Fig. 8. Measured temperatures at all three locations rise progressively with operating time. While all evaluated models capture the general warming trends, substantial differences arise in predicted temperature amplitudes and curve tracking capability. At the motor housing and bearing housing measurement points, PG-UNet closely aligns with the measured profiles and accurately reflects the temperature variations. At the ball screw measurement point, differences among the models become more evident, yet PG-UNet maintains reliable tracking of the overall temperature trend. By contrast, MK-UNet, U-KAN, and ResUnet show noticeable fluctuations in curve tracking across the evaluated measurement points.

Fig. 9 illustrates the calibrated temperature fields over time, showing clear differences among the methods in reconstructing local thermal features and spatial gradients. While preserving sharp geometric boundaries across components, PG-UNet clearly captures the segmented thermal distribution along the motor housing, localized high-temperature regions on the bearing housing, and the axial temperature gradient along the ball screw. In contrast, MK-UNet yields an overly smoothed temperature field that makes local temperature variations less clear, whereas U-KAN and ResUnet produce obvious local high-temperature responses in certain regions. For consistent visual comparison, all temperature fields are displayed on a unified color scale from 20 to 56 °C. Black patches within the component regions correspond to predicted temperatures falling below the 20 °C lower threshold, representing out-of-range outputs rather than missing regions caused by segmentation. Specifically, under operating condition C4, the local minimum predictions of MK-UNet, U-KAN, and ResUnet drop below this lower bound, producing dark regions across component surfaces. Furthermore, U-KAN and ResUnet also yield predictions exceeding the upper threshold of the color scale, causing color scale saturation in locally bright areas. Conversely, the temperature field predicted by PG-UNet spans from 20.41 to 55.77 °C, remaining entirely within the unified display range and preserving complete component contours alongside internal thermal gradients.

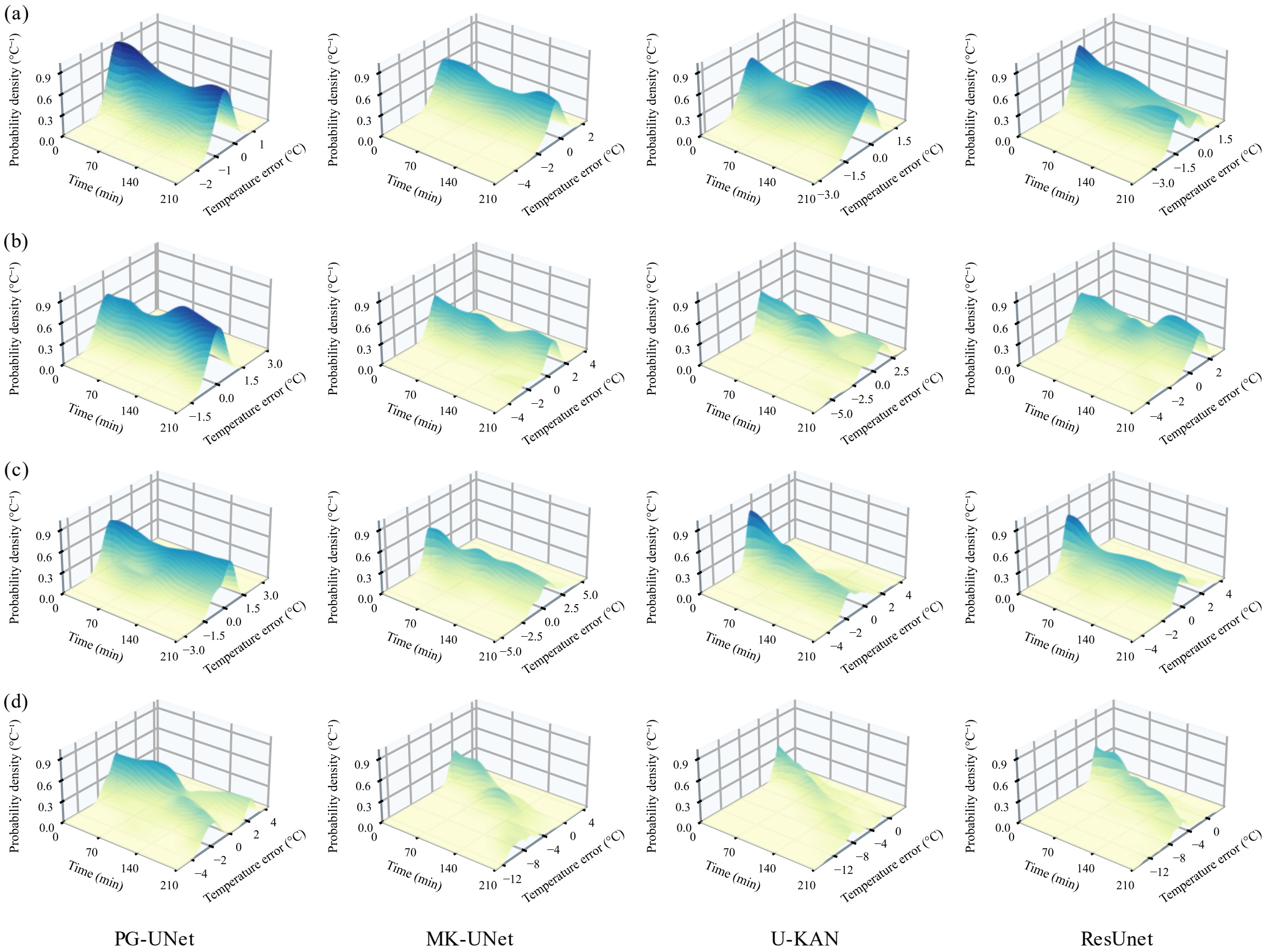

Fig. 7 Probability density distributions of temperature calibration errors for different methods under different operating conditions. (a) C1; (b) C2; (c) C3; (d) C4.

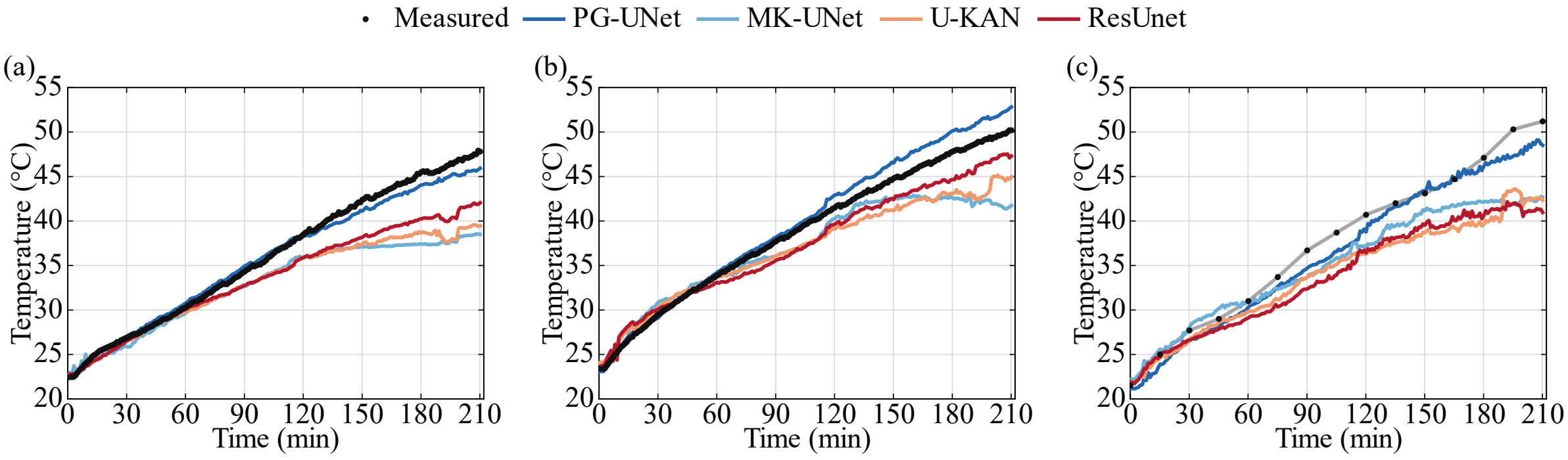

Fig. 8 Comparison of measured and calibrated temperatures at measurement points. (a) Motor; (b) Bearing housing; (c) Ball screw.

To analyze the radiometric decoding mechanism of PG-UNet and its surface-specific correction behavior, the state at 106 min under operating condition C4 is examined in terms of estimated effective emissivity, ball screw viewing angle effects, reflected radiation contributions, and resulting temperature corrections, as presented in Fig. 10. Fig. 10(a) maps the spatial distribution of effective emissivity across the assembly. The estimated effective emissivities of the motor housing and bearing housing are approximately 0.883 and 0.744, respectively, whereas that of the ball screw is approximately 0.601. This difference shows the clear radiative non-uniformity across machine tool surfaces and confirms that a uniform emissivity assumption is inadequate. Fig. 10(b) details the transverse profiles of viewing angle and effective emissivity across the ball screw. Moving laterally from the centerline toward either edge increases the viewing angle and correspondingly reduces the effective emissivity. Simultaneously, the discrepancy between the fully decoded temperature and that derived under a normal-viewing-angle assumption widens toward the edges, confirming the necessity of accounting for angular dependence on curved surfaces. Fig. 10(c) shows the spatial distribution of the estimated reflected radiation term, quantifying the contribution of radiation emitted by adjacent structures and reflected into the thermal camera. Driven by surface-specific emissivities and inter-region reflection couplings, this reflected component displays distinct spatial patterns across different parts. Fig. 10(d) shows the differential map between the calibrated temperature and the raw camera apparent temperature, with red and blue denoting positive and negative corrections, respectively. Positive corrections occur on most surfaces, while a localized negative correction appears in the central region of the motor housing where the PT100 sensor covers the surface. Overall, these results verify that by jointly integrating effective emissivity, curved-surface viewing angles, and inter-region reflected radiation, PG-UNet performs physically differentiated radiometric correction across components and local geometries rather than applying a uniform offset, enabling accurate temperature field calibration for complex multi-material assemblies.

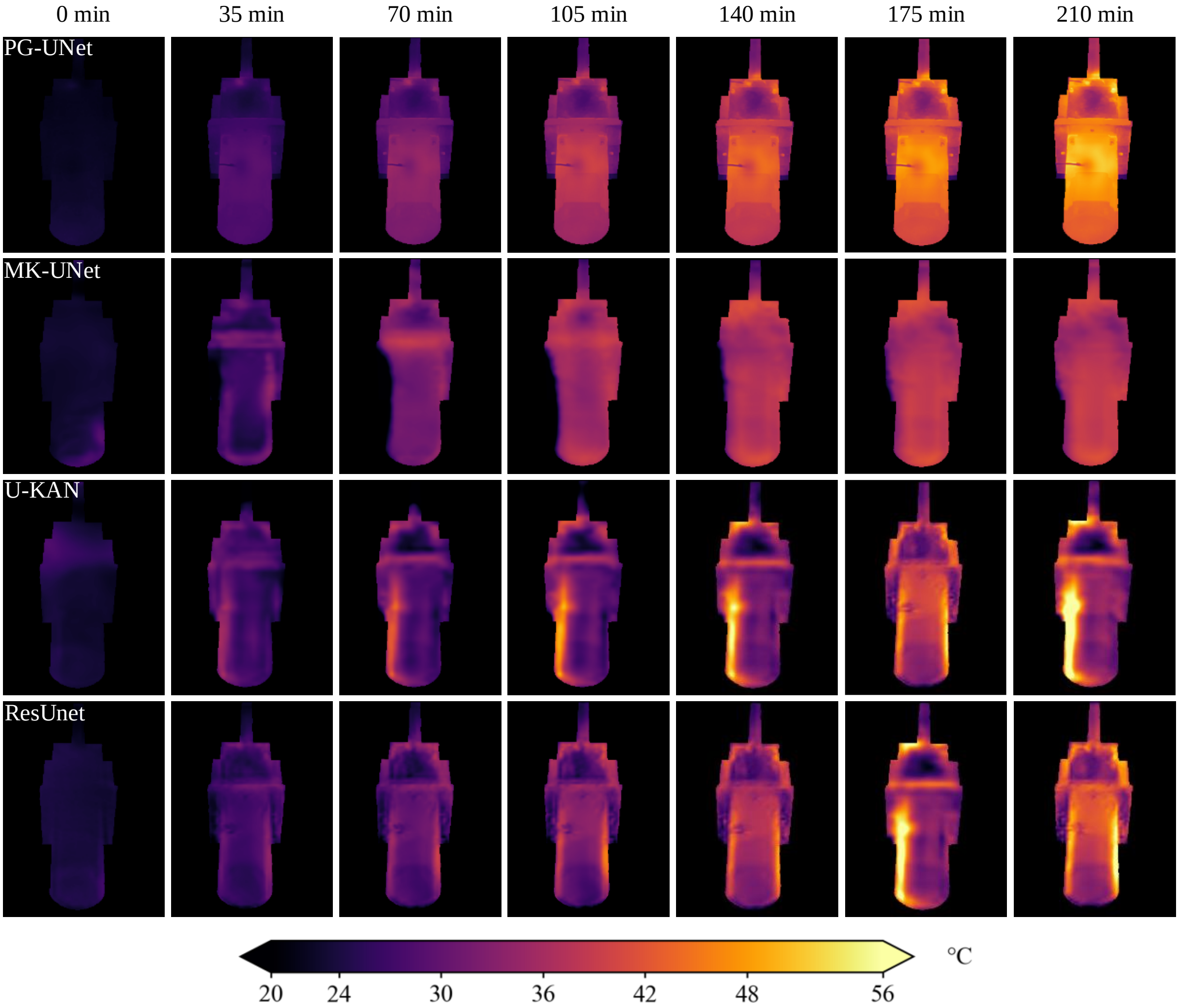

Fig. 9 Comparison of calibrated temperature fields from different methods.

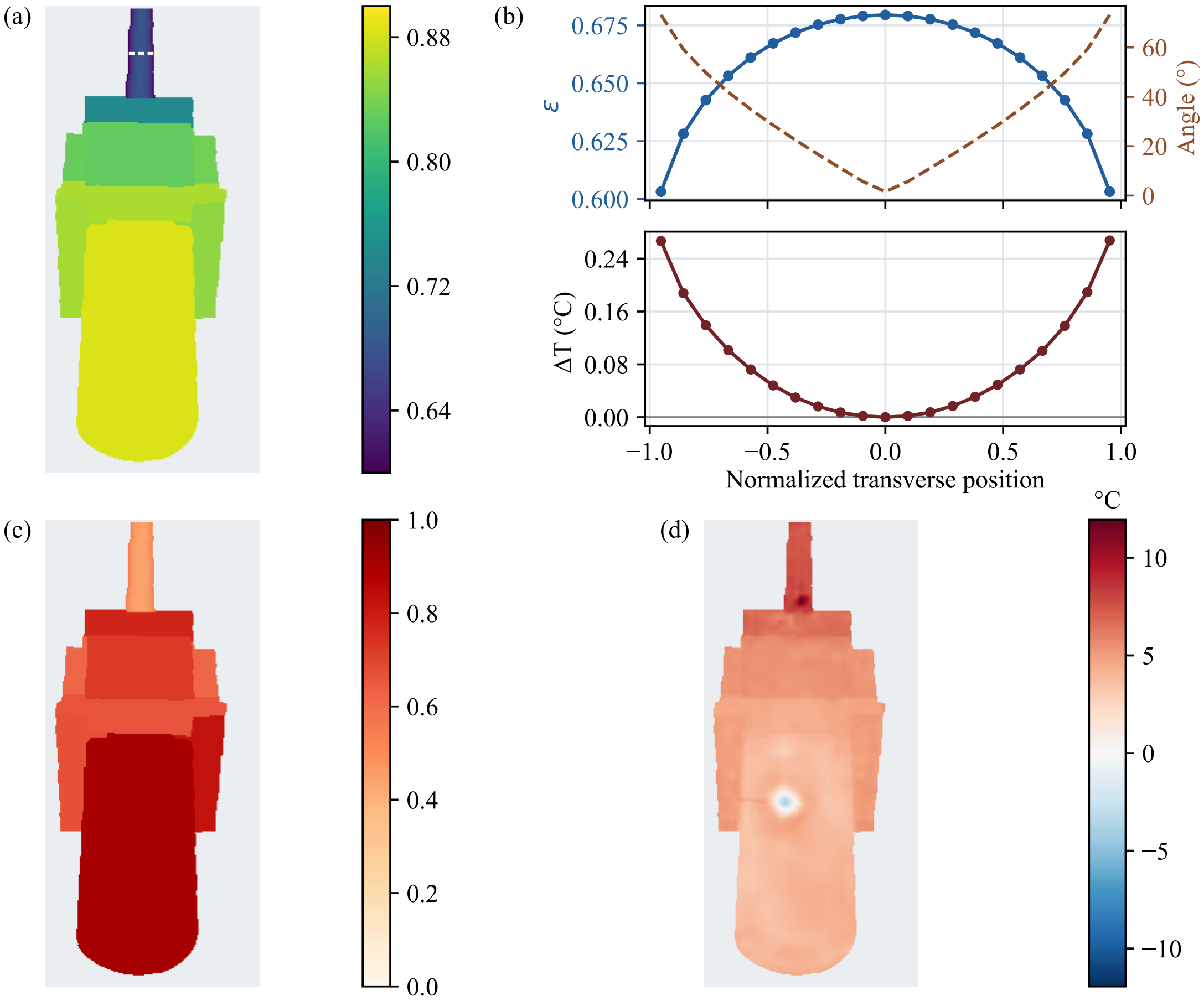

Fig. 10 Radiometric correction. (a) Effective emissivity; (b) Angular dependence; (c) Reflected radiation; (d) Temperature correction.

## 3.4 Ablation study

To evaluate the individual contributions of the PRFI module and the physics-informed loss to temperature field calibration, ablation experiments are conducted comparing the full PG-UNet against three variants, namely the model without the PRFI module, the model without the physics-informed loss (retaining only contact measurement supervision), and the U-Net++ baseline. As shown in Fig. 11, the full PG-UNet consistently achieves the lowest RMSE and MAE across all four operating conditions, outperforming all other comparative models. Compared with the variant without the PRFI module, the full model yields lower calibration errors under every operating condition. This improvement confirms that establishing cross-region feature interactions through partitioned reflection weights strengthens the capacity of the network to model radiative couplings across distinct surfaces.

Excluding the physics-informed loss leads to a significant increase in calibration errors across all operating conditions, with the degradation becoming particularly severe under conditions C3 and C4. Because these two conditions correspond to higher feed rates, increased heat generation produces larger temperature rises and steeper thermal gradients across machine tool components. Consequently, the spatial non-uniformity of surface radiation becomes more pronounced, and the coupling between emitted and reflected radiation exerts a stronger influence on infrared measurements. Under such complex thermal states, purely data-driven feature mapping fails to adequately constrain the relationship between radiometric observations and true surface temperatures. By contrast, incorporating the radiometric consistency constraint within the physics-informed loss embeds the partitioned radiation model directly into training, effectively constraining network predictions and improving calibration accuracy under high-feed-rate operating conditions.

Furthermore, the full PG-UNet outperforms the U-Net++ baseline across all evaluated conditions, demonstrating that the regional feature interaction mechanism and physics-informed regularization complement each other. Overall, these ablation results confirm that both the PRFI module and the physics-informed loss play important roles in enhancing the temperature calibration accuracy and robustness of PG-UNet.

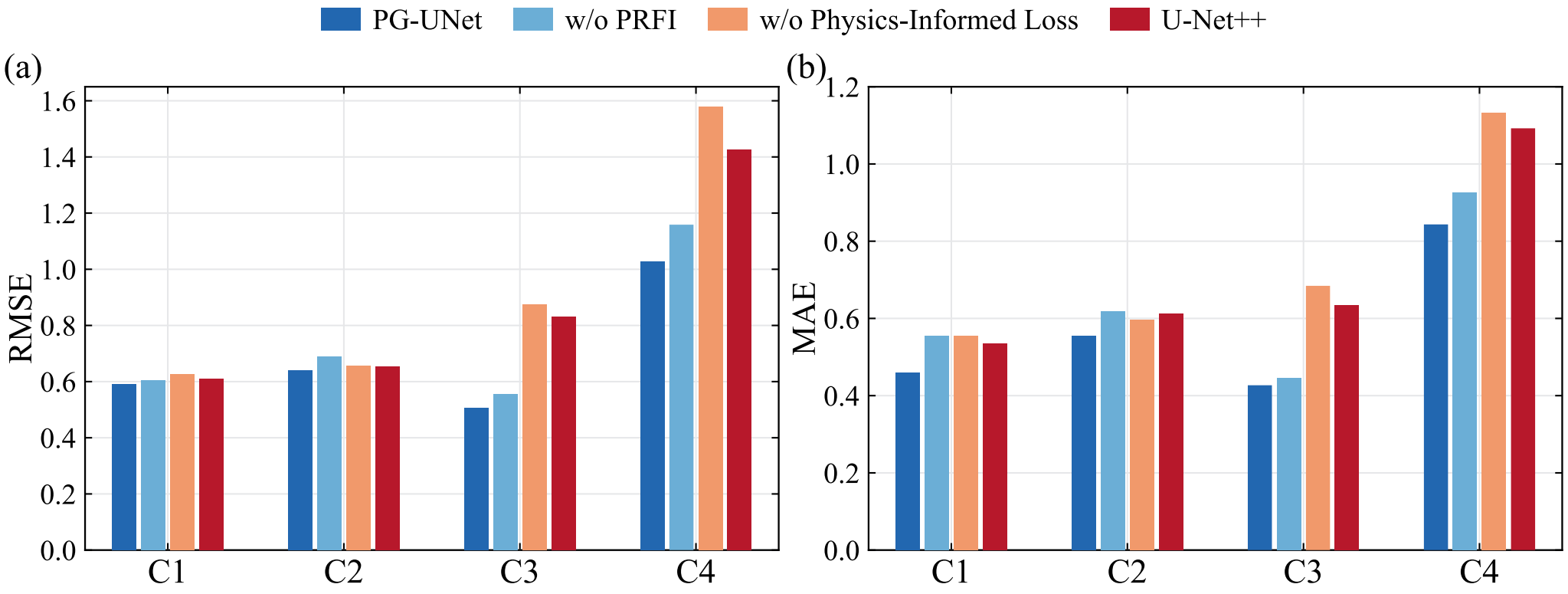

Fig. 11 Comparison of temperature calibration errors in the ablation study. (a) RMSE; (b) MAE.

## 3.5 Thermal error prediction and verification

To predict the machine tool thermal errors, a hybrid spatial-temporal neural network, CNN-GRU [33], is employed as illustrated in Fig. 12 and Table 2. Specifically, the sequential multi-frame thermal images are first processed by a down-sampling block to focus on critical target regions and reduce computational overhead. In the spatial feature extraction stage, the downsampled frames are sequentially fed into a CNN. It first applies two groups of 2D convolution with sigmoid linear unit activation (Conv2D + SiLU) and average pooling (AvgPool) to capture local temperature gradients. An adaptive average pooling (Adaptive AvgPool) block then unifies the spatial dimension, which is then flattened (Flatten) and dense-compressed (FC + SiLU) to generate a low-dimensional spatial feature vector. In the temporal modeling stage, the sequential spatial features are fed into a gated recurrent unit (GRU) stack to capture the long-term dynamic thermal behavior. Finally, a fully connected (FC) layer maps the temporal representations to predict the thermal error over time.

Thermal images calibrated by PG-UNet, MK-UNet, U-KAN, and ResUnet, along with uncalibrated thermal images, are fed separately into the network, with the measured thermal errors serving as the reference, as shown in Fig. 13. The results show that predictions using thermal images calibrated by PG-UNet achieve the lowest RMSE and MAE across all four operating conditions, with average values of 3.09 μm and 2.67 μm, respectively. Compared with the uncalibrated thermal images, these values correspond to reductions of 58.40% in RMSE and 60.05% in MAE. This demonstrates that PG-UNet not only improves temperature calibration accuracy but also enhances subsequent thermal error prediction by providing more reliable temperature inputs for thermal error modeling.

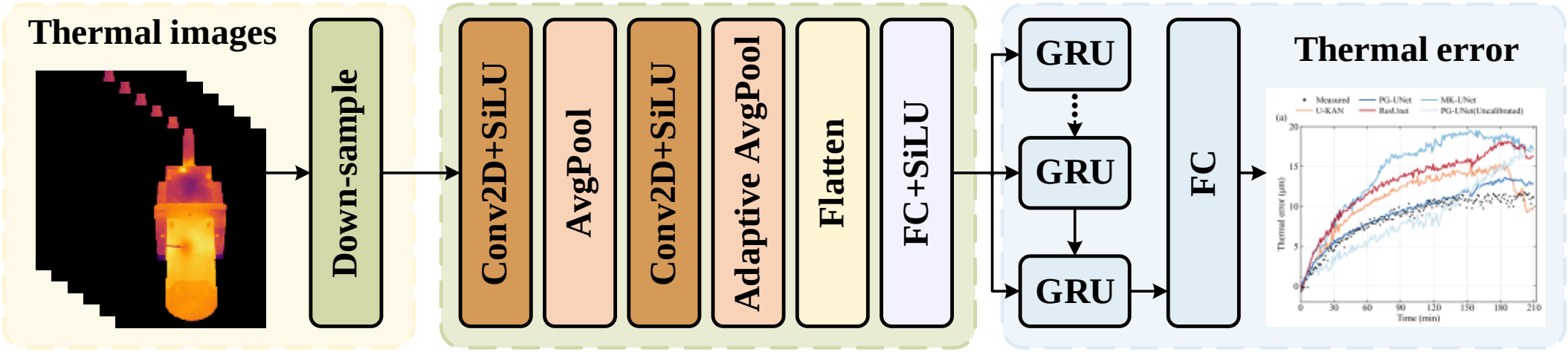

Fig. 12 Overall framework of CNN-GRU.

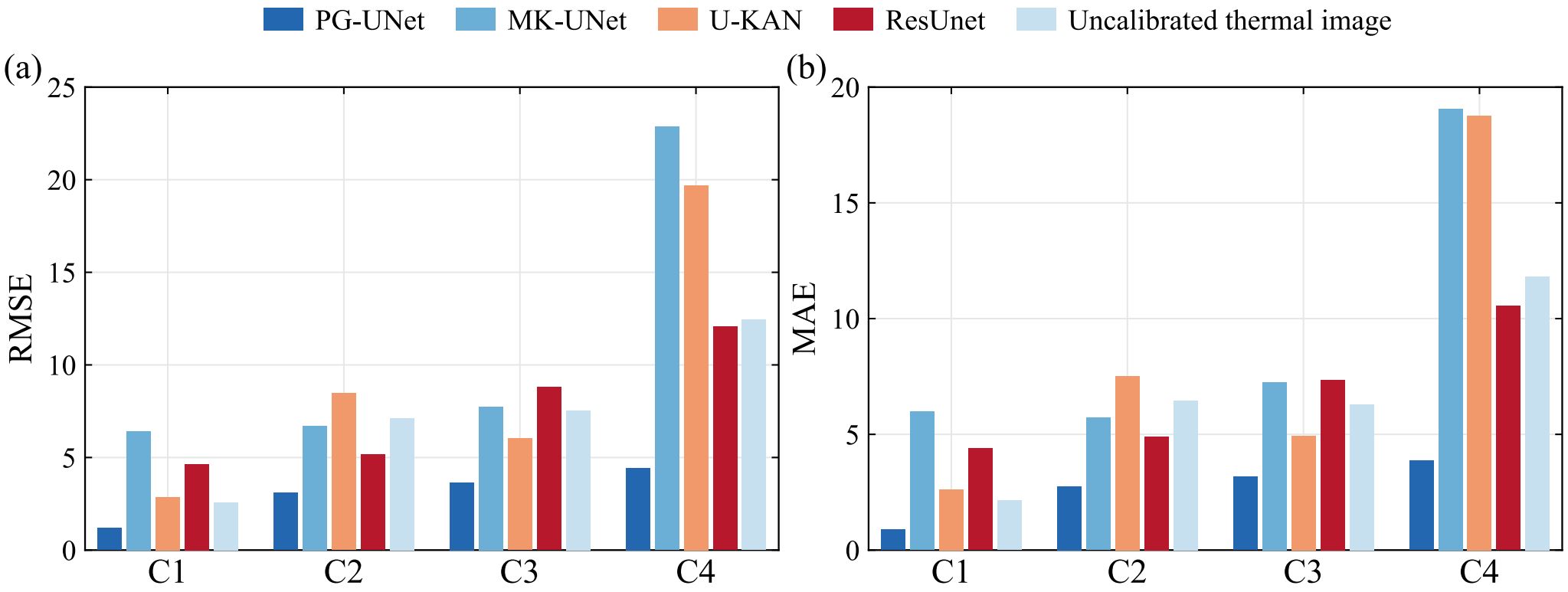

Fig. 13 Comparison of thermal error prediction performance using different thermal image inputs. (a) RMSE; (b) MAE.

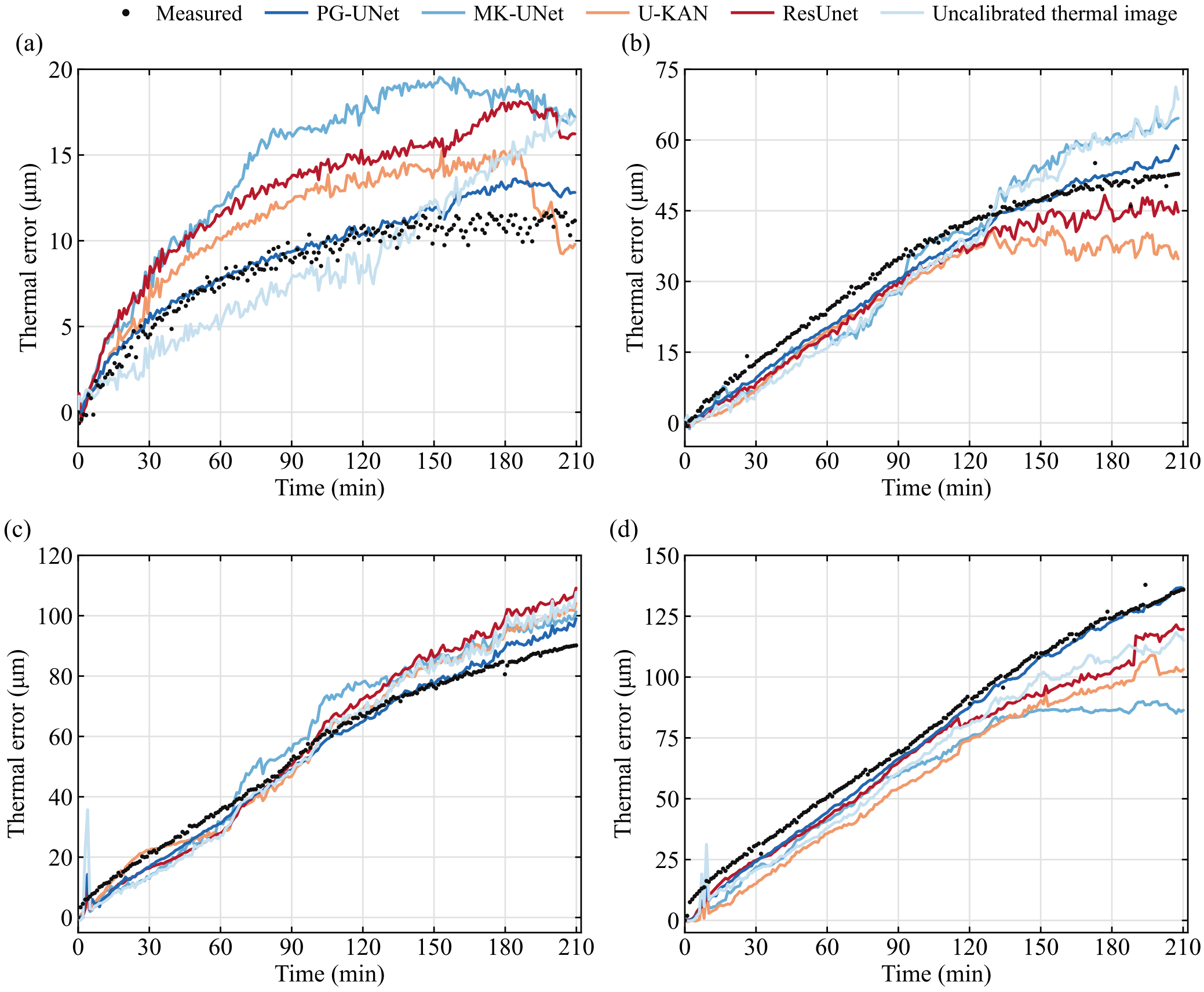

Fig. 14 Thermal error predictions using different thermal image inputs. (a) C1; (b) C2; (c) C3; (d) C4.

Fig. 14 compares the predicted thermal error curves across operating conditions C1 to C4, showing clear differences among the results obtained from different input thermal images. Under condition C1, all methods generally capture the trend of the thermal error, but the predictions based on MK-UNet, U-KAN, and ResUnet deviate from the measured values during certain periods, while those from the uncalibrated thermal images exhibit noticeable fluctuations. Under conditions C2 and C3, as the thermal error gradually accumulates, the differences among the methods become more obvious, with several comparative models showing persistent overestimation or underestimation relative to the measured curves. Under the high feed rate condition C4, these errors become even larger, as the predictions from MK-UNet, U-KAN, ResUnet, and the uncalibrated thermal images all deviate noticeably in the later stage of operation and fail to accurately track the continued increase in the measured thermal error. In contrast, the predictions using thermal images calibrated by PG-UNet maintain close agreement with the measured curves across all four operating conditions, particularly under conditions C3 and C4 where thermal error accumulation is more significant. This suggests that the comparative calibration methods do not sufficiently compensate for surface emissivity differences and inter-region reflections, allowing residual temperature errors to propagate into subsequent thermal error prediction. By combining PRFI with radiometric physical constraints, PG-UNet reduces temperature calibration errors and provides more reliable inputs for the CNN-GRU network, thereby improving thermal error prediction accuracy under different operating conditions.

Table 2 Parameters of CNN-GRU.

| Type of layer | Specific operation | Channel/Kernel size/Stride/Padding | Input size | Output |
| --- | --- | --- | --- | --- |
| Conv-1 | 2D convolution | 8 / 3×3 / 1 / 1 | (3, 24, 18) | (8, 24, 18) |
| | SiLU | / | (8, 24, 18) | (8, 24, 18) |
| | Average pooling | 8 / 2×2 / 2 / 0 | (8, 24, 18) | (8, 12, 9) |
| Conv-2 | 2D convolution | 12 / 3×3 / 1 / 1 | (8, 12, 9) | (12, 12, 9) |
| | SiLU | / | (12, 12, 9) | (12, 12, 9) |
| | Adaptive average pooling | / | (12, 12, 9) | (12, 4, 3) |
| Flatten | Flattening | / | (12, 4, 3) | 144 |
| FC-1 | Linear projection | / | 144 | 24 |
| | SiLU | / | 24 | 24 |
| GRU | Temporal feature learning | / | (16, 24) | (16, 16) |
| | Last hidden state selection | / | (16, 16) | 16 |
| FC-2 | Linear projection | / | 16 | 1 |

## 4. Conclusion

To address the infrared temperature measurement deviations caused by surface emissivity differences among components, reflected radiation among regions, and viewing angle variations on curved surfaces in machine tool feed systems, this study proposes a temperature field calibration method named PG-UNet that integrates PRFI and radiometric physical constraints. The main conclusions are summarized below:

(1) An infrared temperature field calibration network integrating PRFI and physics-guided decoding is constructed. Feature associations across regions are established using regional average features, learnable reflection weights, and emissivity modulation. A radiometric decoding model is formulated by incorporating effective emissivity, reflected radiation, and the viewing angle of the ball screw, while a radiometric consistency constraint is introduced into the joint loss function, thereby achieving full-field temperature calibration under sparse contact measurement supervision.

(2) Comparative experiments under multiple operating conditions validate the temperature field calibration performance of PG-UNet. Compared with MK-UNet, U-KAN, and ResUnet, PG-UNet produces calibration errors that are more concentrated around zero across the four feed rate operating conditions, achieving average RMSE and MAE values of only 0.691 °C and 0.571 °C. Furthermore, PG-UNet accurately tracks the temperature rise variations of the motor housing, bearing housing, and ball screw, and completely reconstructs the component contours and local temperature gradients, demonstrating higher calibration accuracy and stability.

(3) Thermal images calibrated by different methods are fed into the same CNN-GRU network for thermal error prediction. The results show that PG-UNet achieves the lowest prediction RMSE and MAE under all four operating conditions, with average values of 3.09 μm and 2.67 μm, representing reductions of 58.40% and 60.05%, respectively, compared with the uncalibrated thermal images. These findings indicate that the proposed method significantly improves the reliability of infrared temperature information and the accuracy of downstream thermal error prediction.

## CRediT authorship contribution statement

**Yicong Hui:** Writing – original draft, Visualization, Validation, Software, Methodology, Investigation, Formal analysis, Data curation, Conceptualization. **Shaoke Wan:** Writing – review & editing, Supervision. **Gaoqing Zhao:** Data curation. **Xiaohu Li:** Writing – review & editing, Supervision, Resources, Project administration, Funding acquisition.

## Declaration of Competing Interest

The authors declare that they have no known competing financial interests or personal relationships that could have appeared to influence the work reported in this paper.

## Data availability

Data will be made available on request.

## Acknowledgments

This work was supported by the National Natural Science Foundation of China under Grant (No. U24B2062, 52475533), Key Project of Shaanxi Provincial Natural Science Foundation (2025JC-QYXQ-025), Shaanxi Provincial Project (2023STZZK04), Scientific Research Special Project of China National Machinery Industry Corporation (ZDZX2024-39, JGZD202301). The authors express their gratitude for their support.